\documentclass[11pt]{article}
\usepackage[preprint]{acl}

\usepackage{times}
\usepackage{latexsym}
\usepackage[T1]{fontenc}
\usepackage[utf8]{inputenc}
\usepackage{microtype}
\usepackage{inconsolata}
\usepackage{graphicx}
\usepackage{booktabs}
\usepackage{xcolor}
\usepackage{multirow}

\newcommand{\bzd}[1]{\textit{#1}}

\title{When Linguistic Annotations Hurt Downstream MT: Causal Evidence from Interlinear Glossed Bribri}

\author{Ernesto Garcia-Estrada \and Carlos Escolano \and José A. R. Fonollosa \\
  Universitat Politècnica de Catalunya \\
  \texttt{\{luis.ernesto.garcia,carlos.escolano,jose.fonollosa\}@upc.edu}}

\begin{document}
\maketitle

\begin{abstract}
When neural machine translation (MT) models are trained to generate intermediate morphosyntactic glosses before translating extremely low-resource languages, translation quality often fails to improve. Prior work attributes this bottleneck to inaccurate generated analyses, resting on an untested premise: that the model actually conditions on the intermediate gloss rather than producing it post hoc. Using a newly assembled corpus of 13{,}999 interlinear glossed Bribri items---a vulnerable Chibchan language---of which 4{,}082 are naturally occurring and the remainder rule-generated, we test this premise directly via causal tag perturbations. Standalone gloss supervision teaches a 4B decoder-only model to gloss existing text accurately, with diminishing returns beyond 25\% of annotations, but yields no reliable direct translation gain.  When trained to generate glosses inline before translating, the model \emph{does} condition on the gloss in its prefix: single-tag corruptions shift target realizations in 25--43\% of decodes (0\% for unrelated edits). Crucially, adding standalone gloss supervision more than doubles gloss adherence (66--88\% flips) without improving self-generated inline glosses, degrading translation ($-1.4$ to $-2.6$ chrF across two seeds). Glossing existing text is annotation, whereas generating an intermediate gloss from the source language is planning; strengthening adherence to an unimproved plan amplifies its errors.
\end{abstract}

\section{Introduction}

Bribri is an extremely low-resource language (XLR) of the Chibchan family, spoken by approximately 7,000 people in southern Costa Rica \citep{inec2011}, classified as vulnerable \citep{moseley2010}, and scarce in digital textual resources. The largest openly available parallel corpus contains only 10,000 sentences---predominantly from traditional and cultural domains---far too few to train a competitive neural machine translation (MT) system from bitext alone \citep{feldman2020}. However, as is common for documented XLRs, Bribri possesses rich descriptive resources, including a reference grammar and interlinear glossed texts (IGT) pairing source text with word-by-word morphosyntactic glosses.

This raises a natural question: if we supply a model with IGT analyses as an intermediate reasoning step before generating a translation, does explicit morphosyntactic analysis improve translation quality? Recent findings are discouraging. \citet{aycock2025} separate a reference grammar into parallel examples and grammatical explanations, finding that translation gains stem almost entirely from the examples; explanations add nothing beyond vocabulary coverage, even though they improve performance on standalone linguistic tasks. Similarly, \citet{pei2026} fine-tune models to generate linguistic reasoning traces constructed from dependency trees, dictionaries, and grammar rules, concluding that models learn the surface format of the trace while generating erroneous analyses that propagate into translation errors.

Yet the diagnosis in \citet{pei2026}---and the broader push to improve linguistic trace generators---rests on an untested causal premise: that the model actually conditions its translation on the analysis it generates. An equally plausible alternative is that the analysis is produced post-hoc or ignored during decoding, in which case trace quality is irrelevant and improving the analyzer will yield no translation gains. Both hypotheses predict the exact same empirical pattern observed in prior work---gold-supplied analyses help, while model-generated ones do not---yet they point in opposite research directions. Resolving this tension is fundamentally a question of reasoning faithfulness \citep{turpin2023}: does the model use the intermediate gloss it writes? Following \citet{lanham2023}, who test chain-of-thought faithfulness by injecting errors into reasoning traces and measuring whether final answers shift, we apply causal perturbation tests to both supplied and self-generated glosses in Spanish--Bribri MT.

Consistent with prior findings that linguistic traces do not improve MT \citep{aycock2025,pei2026}, our experiments show why: the model does condition on the gloss it generates, but standalone gloss supervision strengthens adherence to that gloss without improving how it is planned from the source, so translation degrades. Specifically, we make three contributions:

\begin{itemize}\itemsep0pt
\item \textbf{Saturation without translation transfer:} Across a data-scarcity sweep, Bribri glossing reaches 91\% of full-data accuracy with a quarter of the annotations, yet translation quality does not move (\S\ref{sec:glossing}).
\item \textbf{Causal faithfulness on supplied and own glosses:} Tag perturbations on both gold and self-generated glosses show that models trained to gloss inline actively condition translations on their gloss prefix, confirming prior work's faithfulness premise (\S\ref{sec:uses}).
\item \textbf{A dissociation between analysis and planning:} Training a model to gloss better more than doubles gloss adherence, yet leaves self-generated glosses unchanged and \emph{degrades} translation---showing that glossing existing text and planning a gloss for an unseen target sentence are distinct abilities (\S\ref{sec:better}).
\end{itemize}

\section{Glossed Bribri}
\label{sec:resource}

To study morphosyntactic supervision in Spanish$\to$Bribri (\texttt{es}$\to$\texttt{bzd}) translation, we assembled naturally occurring glossed sentences from \citet{floressolorzano2017}, \citet{jara2018}, \citet{jara1993}, \citet{jara2008}, \citet{jara2022}, and \citet{garcia2015} (4,082 after alignment filtering), spanning five glossing conventions (\texttt{fst}, \texttt{leipzig-es}, \texttt{leipzig}, \texttt{free-es}, and \texttt{lex}; Appendix~\ref{sec:conventions}). Conventions vary in how directly they supply target vocabulary in \texttt{es}$\to$\texttt{bzd}: \texttt{fst} provides Bribri lemmas outright, whereas the others provide Spanish or English glosses requiring lexical translation.

Using morphological rules from the grammar and a Bribri--Spanish dictionary \citep{krohn2025dicc}, our rule-based generator produces 10,052 synthetic glossed items across three regimes (Appendix~\ref{sec:datadetail}). Combining scraped and synthetic items yields 14,692 raw examples; keeping strict one-to-one word-to-gloss alignments drops 693 items (4.7\%), leaving 13,999 glossed items (4,082 published; 9,917 generated). In-domain evaluation uses only held-out published sentences (963 glossed items; 822 alignment-filtered; \texttt{leipzig} and \texttt{lex} appear only in synthetic training data; breakdown in Appendix~\ref{sec:datadetail}). Because underlying sources carry restrictive or unstated licenses, the raw corpus is not redistributed; code is at \url{https://anonymous.4open.science/r/causal-bribri-DA7B/}.

\section{Setup}
\label{sec:setup}

All arms fine-tune \texttt{Qwen/Qwen3.5-4B} \citep{qwen3.5} with LoRA \citep{hu2022lora} on all linear projections for \textbf{9,507 gradient steps} (hyperparameters and prompt templates in Appendices~\ref{sec:datadetail}--\ref{sec:prompts}). Every arm shares 59,388 translation examples (\texttt{es}$\to$\texttt{bzd}: 28,294; \texttt{bzd}$\to$\texttt{es}: 28,294; back-translation: 2,800; of these, $\approx$37\% are naturally occurring parallel sentences and the rest augmented) and differs only in gloss rows (Table~\ref{tab:arms}): \textbf{control} adds none (5.12 translation passes); \textbf{treatment} adds 41,997 standalone rows (13,999 each for \textbf{G1} sentence glossing, \textbf{G2} gloss-to-Bribri realization, and \textbf{G3} single-word glossing; 3.00 passes); \textbf{chain} adds 13,999 inline \texttt{<gloss>} $\to$ \texttt{<bzd>} rows for \texttt{es}$\to$\texttt{bzd} (4.15 passes); and \textbf{combined (+G1--3)} adds both (115,384 rows; 2.64 passes).

We evaluate \texttt{es}$\to$\texttt{bzd} on chrF \citep{popovic2015}, chrF++ and BLEU \citep{post2018} (in the release code) on out-of-domain AmericasNLP \citep{americasnlp2021} (1,003 sentences; training split in all arms) and in-domain scraped test data (977 sentences: 963 glossed items plus 14 unglossed items), using beam 4 and greedy decoding with strict \texttt{<bzd>} span parsing. On AmericasNLP, our control reaches 24.14 chrF / 25.18 chrF++ (beam 4, seed 13; $23.77 \pm 0.33$ chrF across three seeds) on Jara-normalized references, comparable to published baselines (references and splits may differ): 24.96 chrF for the system of \citet{sheffield2023} as scored by \citet{americasnlp2023}, and 25.58 chrF++ for the same system
re-evaluated by \citet{americasnlp2024}.

\section{Gloss Supervision Teaches Glossing, Not Translation}
\label{sec:glossing}

Before testing inline gloss generation, we first establish whether standalone gloss supervision (\textbf{treatment}) teaches Bribri morphosyntax and transfers to direct translation. As shown in Table~\ref{tab:glossing}, the treatment learns glossing reliably while the control fails: exact gloss-unit accuracy rises from 2.5\% to 55.8\% (56.0\% and 56.5\% on seeds 14--15), valid unit-count rates rise from 49.0\% to 96.5\%, and category F1 reaches .92--.97. Learning saturates early: 25\% of glossed items (\texttt{gloss25}) reaches 50.8\% unit accuracy (91\% of full-data accuracy) and lifts every category F1 above .85---a practical benchmark for documentation projects, where automatic glossing is usually approached by multilingual pretraining over pooled
IGT \citep{ginn2024glosslm} rather than by monolingual supervision on a
few thousand items. Because off-the-shelf LLMs score near chance on Bribri grammatical features \citep{vasselli2026} and our control scores 2.5\%, gains stem from gloss supervision rather than pretraining.

\begin{table}[t]
\centering\small
\setlength{\tabcolsep}{4pt}
\begin{tabular}{@{}lrrrrr@{}}
\toprule
\textbf{Arm} & \textbf{units} & \textbf{ERG} & \textbf{PL} & \textbf{DEM} & \textbf{PERS} \\
\midrule
control    & 2.5\%  & .000 & .000 & .000 & .013 \\
gloss25    & 50.8\% & .951 & .857 & .918 & .911 \\
gloss50    & 53.9\% & .974 & .892 & .950 & .919 \\
treatment  & 55.8\% & .967 & .922 & .939 & .933 \\
\midrule
chain      & 24.4\% & .673 & .529 & .652 & .712 \\
+G1--3     & 53.6\% & .959 & .860 & .930 & .909 \\
\bottomrule
\end{tabular}
\caption{Task G1 accuracy on 822 held-out glossed sentences (seed 13). \emph{units} is exact gloss-unit accuracy; category F1 (ERG, plural, demonstrative, person) is scored on length-matched outputs (401/822 for \texttt{chain}, 778 for \texttt{+G1--3}; agentive and negation tags behave like ERG). \texttt{chain} and \texttt{+G1--3} are discussed in \S\ref{sec:uses}--\ref{sec:better}.}
\label{tab:glossing}
\end{table}

Despite strong glossing, translation does not reliably improve (Table~\ref{tab:translation}). Across paired per-seed differences ($df{=}2$), no comparison survives Holm--Bonferroni correction (smallest adjusted $p{=}.12$); while sentence-level bootstrap shows an out-of-domain beam-4 gain in two seeds ($+0.75$, $+0.66$), the effect fails to replicate across runs, and in-domain chrF drops slightly ($-0.47$, $-0.79$). Neither gloss fractions nor six grammatical categories show a positive dose--response. Equal steps give the control more translation passes than the treatment (5.12 vs.\ 3.00), a confound partly addressed by within-checkpoint comparison in \S\ref{sec:better} (see \hyperref[sec:limitations]{Limitations}).

\begin{table}[t]
\centering\small
\setlength{\tabcolsep}{4pt}
\begin{tabular}{@{}llrrrr@{}}
\toprule
\textbf{Set} & \textbf{Dec.} & \textbf{ctrl} & \textbf{treat} & \textbf{$\Delta$} & \textbf{$p$} \\
\midrule
AmNLP   & beam 4 & 23.77 (.33) & 24.26 (.12) & $+$0.50 & .14 \\
scraped & beam 4 & 36.46 (.12) & 35.99 (.18) & $-$0.47 & .03 \\
AmNLP   & greedy & 22.69 (.50) & 22.88 (.09) & $+$0.19 & .62 \\
scraped & greedy & 35.33 (.16) & 34.54 (.31) & $-$0.79 & .03 \\
\bottomrule
\end{tabular}
\caption{Treatment vs.\ control chrF over seeds 13--15 (mean and SD). $\Delta$ is mean per-seed difference; $p$ is a two-sided paired $t$-test ($df{=}2$). None survives Holm correction.}
\label{tab:translation}
\end{table}

\section{The Model Reads the Gloss in Its Prefix}
\label{sec:uses}

To test whether the \textbf{chain} arm conditions on its \texttt{<gloss>} prefix before generating \texttt{<bzd>}, we inject a single tag corruption into gold glosses and teacher-force the altered prefix before decoding. From 306 tag-bearing held-out sentences (\texttt{fst} and \texttt{leipzig-es}), 137 admit a valid corruption whose target word overtly carries the category, yielding 111 \textsc{person} items (swapping a pronoun's person digit to another attested tag of equal token length) and 53 \textsc{plural} items (deleting the plural marker, which shortens the prefix by 1--2 tokens and makes \textsc{person} our cleanest length-matched test). Each is paired with a tense/aspect edit on another word (\textbf{unrelated}) to control for prefix perturbation (details in Appendix~\ref{sec:datadetail}). We measure \textbf{sensitivity}, the drop in reference log-probability ($\Delta\log p$, in nats) under the corrupted vs.\ gold gloss, over the whole sentence and on the target word; and \textbf{flip rate}, the share of greedy decodes whose overt target realization shifts to match the corruption (Appendix~\ref{sec:metrics}).

\begin{table}[t]
\centering\small
\setlength{\tabcolsep}{4pt}
\begin{tabular}{@{}l@{\hspace{6pt}}lrr@{}}
\toprule
 & & \textbf{\textsc{person}} & \textbf{\textsc{plural}} \\
\midrule
\multicolumn{2}{@{}l}{\emph{reference $\Delta\log p$ (nats)}} & & \\
 & whole sentence  & $+$2.46 {\scriptsize[1.72,3.22]} & $+$2.07 {\scriptsize[1.01,3.26]} \\
 & \quad unrelated & $+$0.56 {\scriptsize[0.09,1.08]} & $+$1.37 {\scriptsize[0.19,2.74]} \\
 & target word     & $+$2.45 {\scriptsize[1.76,3.19]} & $+$1.79 {\scriptsize[0.89,2.84]} \\
 & \quad unrelated & $+$0.06 & $+$0.04 \\
 & gold preferred  & 70\% & 66\% \\
\addlinespace[2pt]
\multicolumn{2}{@{}l}{\emph{greedy flip rate}} & & \\
 & corrupted       & 36\% {\scriptsize[26,46]} & 36\% {\scriptsize[23,50]} \\
 & \quad unrelated & 0\% & 0\% \\
\bottomrule
\end{tabular}
\caption{Single-tag gloss corruptions on the chain arm (seed 13; 111 \textsc{person} / 53 \textsc{plural} items from 137 sentences). $\Delta\log p$ is gold minus corrupted; \emph{unrelated} edits another word; \emph{gold preferred} is the share of items with positive whole-sentence $\Delta$. Brackets show 95\% bootstrap CIs (2,000 draws).}
\label{tab:sensitivity}
\end{table}

Table~\ref{tab:sensitivity} rules out pure post-hoc generation: corrupting a category tag costs $2.45$ nats on the target word (vs.\ $0.06$ for unrelated edits) and flips 36\% of \textsc{person} and 36\% of \textsc{plural} decodes, while unrelated edits flip 0\%. Seed 14 replicates this (\textsc{person} target $\Delta{=}+3.13$ [2.34, 3.94] vs.\ $+0.17$; flip rates 43\% for \textsc{person} and 25\% for \textsc{plural}). To test whether conditioning also holds on \emph{self-generated} glosses rather than supplied gold ones, we also perturb the model's own free glosses across the AmericasNLP and scraped test sets ($\approx$10$\times$ more \textsc{person} items; Appendix~\ref{sec:datadetail}): \textsc{person} flips occur in 29\% [26, 32] (s13) and 30\% [27, 33] (s14) of measurable items vs.\ 0--1\% for unrelated edits, with target-word $\Delta\log p$ of $+1.98$ and $+1.93$ nats (unrelated: $0.00$ and $+0.02$). Table~\ref{tab:example} shows a held-out example: flipping \texttt{3P}$\to$\texttt{1P} shifts both pronoun and ergative allomorph (\bzd{Ie'pa tö}$\to$\bzd{Se' r}; $-3.42$ nats), while free generation (\emph{own gloss}) omits \texttt{ERG} and drops \bzd{tö}, and Spanish stems in \texttt{leipzig-es} leave Bribri lexical choice (\bzd{tchèke} vs.\ \bzd{bikèke}) open.

\begin{table}[t]
\centering\small
\setlength{\tabcolsep}{3pt}
\begin{tabular}{@{}p{0.83\columnwidth}r@{}}
\toprule
\textbf{es:} Ellos talaban pejibaye, \quad \textbf{ref:} \bzd{Ie'pa tö dikó bikèke,} & \\
\midrule
\emph{gold:} {\scriptsize\texttt{3P ERG pejibaye talar.IMP.HAB}} $\to$ \bzd{Ie'pa tö dikó tchèke,} & $-0.00$ \\
\emph{3$\to$1:} {\scriptsize\texttt{\textbf{1P} ERG pejibaye talar.IMP.HAB}} $\to$ \bzd{\textbf{Se' r} dikó tchèke,} & $-3.42$ \\
\emph{unrel.:} {\scriptsize\texttt{3P ERG pejibaye talar.\textbf{REC}.HAB}} $\to$ \bzd{Ie'pa tö dikó tchèke,} & $0.00$ \\
\emph{own:} {\scriptsize\texttt{3P pejibaye talar.IMP.HAB}} $\to$ \bzd{Ie'pa dikó tchèke,} & \\
\emph{ctrl:} {\scriptsize(no gloss)} $\to$ \bzd{Ie'pa dör dikó k\~{u}ék,} & \\
\bottomrule
\end{tabular}
\caption{Held-out example \citep[ex.~71]{jara2018}, greedy decoding (chain arm), selected from items that flip. Forced edits shift grammatical realization (\bzd{Ie'pa tö}$\to$\bzd{Se' r}); right column gives target-word reference $\log p$.}
\label{tab:example}
\end{table}

\section{A Better Glosser Is a Worse Translator}
\label{sec:better}

If models read their glosses and self-generated glosses are imperfect ($\approx$47 chrF against gold; ERG F1 .44--.53), adding standalone gloss supervision (\textbf{+G1--3}, combined arm) should help. Instead, across both seeds (13 and 14), it degrades translation (chrF  metrics in Table~\ref{tab:better}, Appendix~\ref{sec:datadetail}).

Adding G1--G3 more than doubles G1 accuracy on given text ($24.4/25.2\%\to 53.6/53.2\%$) and more than doubles causal gloss-following on both gold and own glosses. On gold glosses, \textsc{person} flips jump from $36/43\%$ to $81/88\%$ and \textsc{plural} flips from $36/25\%$ to $66/66\%$ (unrelated: 0\%). On the model's own glosses, \textsc{person} flips jump from $29/30\%$ to $70/70\%$ (unrelated: 0--1\%) and target-word $\Delta\log p$ rises from $1.98/1.93$ to $5.41/5.89$ nats (unrelated edits often alter outputs as valid tense/aspect changes---54--77\%---but flip pronouns in only 0--1\%). Yet self-generated gloss quality stays flat at $47.1/46.9$ chrF (vs.\ $47.3/46.6$ for chain), with ERG F1 $.51/.49$. Glossing an existing Bribri sentence is annotation; generating a gloss for an unseen target sentence from Spanish is planning. Training annotation strengthens following, not planning.

Because \textbf{+G1--3} follows glosses over twice as strictly without writing better ones, greedy translation drops by $2.21$ and $1.39$ chrF on AmericasNLP and $2.25$ and $2.57$ chrF on scraped test data vs.\ control across seeds 13 and 14 (all 95\% bootstrap CIs exclude zero; chain ranges from $-0.85$ to $+0.21$), and corrupting own \textsc{person} glosses lowers translation chrF by $1.09$ [$0.76, 1.46$] (s13) and $1.05$ [$0.72, 1.41$] (s14) vs.\ $0.64$ and $0.53$ for chain. This is not a tag or truncation artifact (99.9\% of outputs close both tags; 0.1\% hit the length cap; dropping incomplete outputs gives $-2.14$ and $-2.24$ chrF on seed 13), nor is it driven by synthetic glosses alone: on conventions trained only on naturally occurring data (\texttt{leipzig-es}, \texttt{free-es}), routing \textbf{+G1--3} through its own gloss still costs $1.46$ and $1.53$ chrF against control, while \textbf{chain} shows no significant loss on these conventions (Appendix~\ref{sec:ablations}).

Comparing each combined checkpoint against its own direct translation holds weights and pass counts fixed: routing through a self-generated gloss costs $1.34$ and $2.38$ chrF (seed 13) and $2.04$ and $2.07$ chrF (seed 14) on AmericasNLP and scraped data (all CIs exclude zero), while direct translations stay near control ($-0.87/+0.13$; $+0.66/-0.50$). Repairing self-generated glosses toward gold raises chrF monotonically and 8 chrF more steeply per full repair for \textbf{+G1--3} than for \textbf{chain} (CIs exclude zero); the two arms cross between half and three-quarters repair, and at full repair +G1--3 leads chain by 5.5--7.1 chrF, so the bottleneck is gloss planning, not glossing itself (Appendix~\ref{sec:ablations}).

\section{Conclusion}

Gloss supervision reliably teaches a small decoder-only model to gloss, yet does not improve direct translation and degrades it when used as an intermediate reasoning step. Causal perturbations on both supplied and self-generated glosses show why: the model conditions on its gloss, though not exclusively, and standalone gloss training more than doubles adherence without improving source-to-gloss planning. For documentation projects, glossing is worth pursuing for its own sake rather than as an MT scaffold; for reasoning-mediated generation more broadly, stronger adherence to an unimproved trace amplifies its errors.

\section*{Limitations}
\label{sec:limitations}

\paragraph{Experimental scope and seeds.}
Our main negative result in \S\ref{sec:better} rests on two seeds per arm, and the scarcity sweep on one; bootstrap intervals capture test-set variance, not variance across training runs. Holding gradient steps fixed at 9,507 creates unequal pass counts over the training data across arms (2.64--5.12 passes); the within-checkpoint comparison in \S6 and a pass-matched control (Appendix~\ref{sec:ablations}) isolate the gloss step from pass count for the combined--control contrast, but the combined arm still sees the chain rows fewer times than the chain arm does, so the chain$\to$+G1--3 comparison is not pass-matched.

\paragraph{Test-set provenance.}
Three of the 977 scraped test sentences also occur in training (none of the 1,003 AmericasNLP sentences do). A larger set, 242 sentences, comes from texts whose other blocks appear in training, so in-domain scores should be read as upper bounds relative to unseen texts.

\paragraph{Perturbation design.}
Our \textbf{unrelated} edit controls for prefix perturbation at equal token length, not for complete semantic inertness---a model that reads glosses closely should still react to a valid tense/aspect change elsewhere in the sentence, which is why we rely on target-word $\Delta\log p$ and category flip rates rather than sentence-level $\Delta\log p$. Moreover, \textsc{plural} deletion shortens the prefix by 1--2 tokens (unlike our length-matched \textsc{person} test), and our rule-based corruptions were constrained by attestedness and length rather than verified by a native Bribri speaker.

\paragraph{Data, conventions, and evaluation.}
Synthetic items account for 71\% of training glosses, so G1 accuracy partly reflects learning a rule-based generator (though all evaluation uses naturally occurring published texts). Retraining both arms on naturally occurring glosses alone reproduces the dissociation---glossing accuracy doubles, self-generated gloss quality stays flat, and the gloss route costs the combined arm 1.48--2.14 chrF against its own direct output---though on the smaller natural-convention
subset the difference against control is not significant (Appendix~\ref{sec:ablations}). Two conventions (\texttt{leipzig} and \texttt{lex}) appear only in synthetic data and are unevaluated, while \texttt{leipzig-es} has only 74 held-out items. Finally, our experiments cover one ergative language in a single translation direction (\texttt{es}$\to$\texttt{bzd}) and rely on surface metrics (chrF, chrF++, BLEU) because no reliable Bribri sentence encoder or LLM judge exists. No evaluated convention isolates grammatical from lexical information (\texttt{fst} supplies Bribri lemmas, the others Spanish stems), so the value of a correct gloss cannot be attributed to grammar alone; consistent with this, repair gains are largest on \texttt{fst} (Appendix~\ref{sec:ablations}).

\section*{Ethical Considerations}
\label{sec:ethical}

Bribri is a vulnerable language, and our data come from published
descriptive, literary and corpus sources (\S\ref{sec:resource}) used
here for non-commercial research; several carry restrictive or unstated
terms and we hold no redistribution rights. No Bribri speaker took part
in the evaluation: every number we report is automatic, and the
rule-based perturbations and synthetic items were not checked by a
native speaker, so we cannot say how a reader of the language would
judge the outputs we score. For the same licensing reason we do not
release the corpus, only the code, the synthetic generator and pointers
to the original sources, so that the published portion can be
reassembled by anyone with access to them.

\bibliography{custom}

\appendix

\section{Glossing Conventions}
\label{sec:conventions}

Each source follows its own annotation standard, indicated to the model via a prompt tag:
\begin{itemize}\itemsep0pt
\item \texttt{fst}: Finite-state morphological analyzer output containing Bribri lemmas and morphosyntactic tags (e.g., \texttt{ujtö+Sust}).
\item \texttt{leipzig-es} / \texttt{leipzig}: Interlinear glosses following Leipzig Glossing Rules \citep{leipzig2015} with Spanish lexical glosses (e.g., \texttt{casa-PL}).
\item \texttt{free-es}: Word-aligned Spanish lexical equivalents, carrying grammatical tags on roughly a quarter of items (48 distinct tags; Table~\ref{tab:resource}).
\item \texttt{lex}: Synthetic counterpart of \texttt{free-es} (45 distinct tags).
\end{itemize}
\texttt{leipzig} and \texttt{lex} appear only in synthetic data and have no held-out natural test instances.

\section{Data, Training, and Additional Results}
\label{sec:datadetail}

All arms fine-tune \texttt{Qwen/Qwen3.5-4B} \citep{qwen3.5} using LoRA \citep{hu2022lora} ($r{=}32$, $\alpha{=}64$) on all linear projections, with learning rate $2\times 10^{-4}$, cosine schedule, effective batch size 32, maximum sequence length 512, and loss computed on completion tokens only for 9,507 steps. Both combined runs and \texttt{chain\_s14} used per-device batch size 4 with 4 gradient accumulation steps; all other runs used batch size 8 with 2 accumulation steps for the same effective batch size.

Using morphological rules from the grammar and a bilingual dictionary \citep{krohn2025dicc}, the synthetic generator produces 10,052 items (9,917 retained after one-to-one alignment filtering) across three regimes: \textbf{M1 (43\%)} substitutes nouns, place names, and proper names matching POS and semantic similarity to the Spanish gloss; \textbf{M2 (3.5\%)} applies person swaps and negation; and \textbf{M3 (53\%)} generates sentences from a synchronous grammar.

\begin{table}[t]
\centering\small
\setlength{\tabcolsep}{4pt}
\begin{tabular}{@{}llrr@{}}
\toprule
\textbf{Style} & \textbf{Origin} & \textbf{Items} & \textbf{Tags} \\
\midrule
fst        & bribri.net         & 763     & \multirow{2}{*}{227} \\
fst        & generated          & 630     & \\
leipzig-es & Jara Murillo 2018  & 410     & 80 \\
free-es    & four text editions & 2{,}909 & 48 \\
leipzig    & generated          & 5{,}835 & 64 \\
lex        & generated          & 3{,}452 & 45 \\
\midrule
\multicolumn{2}{@{}l}{\emph{published}} & 4{,}082 & \\
\multicolumn{2}{@{}l}{\emph{generated}} & 9{,}917 & \\
\multicolumn{2}{@{}l}{\emph{total}}     & 13{,}999 & \\
\bottomrule
\end{tabular}
\caption{Glossed training data by style, after alignment filtering (published sources: \citet{floressolorzano2017} for \texttt{fst}; \citet{jara1993,jara2008,jara2018,jara2022,garcia2015} for Spanish-glossed styles). \emph{Tags} is the number of distinct tags per style.}
\label{tab:resource}
\end{table}

\begin{table*}[t]
\centering\small
\setlength{\tabcolsep}{5pt}
\begin{tabular}{@{}lrrrrrr@{}}
\toprule
 & \textbf{ctrl} & \textbf{treat} & \textbf{chain} & \textbf{+G1--3} & \texttt{gloss25} & \texttt{gloss50} \\
\midrule
es$\rightarrow$bzd         & 28{,}294 & 28{,}294 & 28{,}294 & 28{,}294 & 28{,}294 & 28{,}294 \\
bzd$\rightarrow$es         & 28{,}294 & 28{,}294 & 28{,}294 & 28{,}294 & 28{,}294 & 28{,}294 \\
back-translation           & 2{,}800  & 2{,}800  & 2{,}800  & 2{,}800  & 2{,}800  & 2{,}800 \\
G1 bzd $\rightarrow$ gloss & --- & 13{,}999 & --- & 13{,}999 & 3{,}499 & 6{,}999 \\
G2 gloss $\rightarrow$ bzd & --- & 13{,}999 & --- & 13{,}999 & 3{,}499 & 6{,}999 \\
G3 word gloss              & --- & 13{,}999 & --- & 13{,}999 & 3{,}499 & 6{,}999 \\
chain es $\rightarrow$ gloss,bzd & --- & --- & 13{,}999 & 13{,}999 & --- & --- \\
\midrule
rows    & 59{,}388 & 101{,}385 & 73{,}387 & 115{,}384 & 69{,}885 & 80{,}385 \\
passes  & 5.12 & 3.00 & 4.15 & 2.64 & 4.35 & 3.79 \\
seeds   & 13--15 & 13--15 & 13,14 & 13,14 & 13 & 13 \\
\bottomrule
\end{tabular}
\caption{Training mixtures across arms (fixed at 9,507 steps). \texttt{gloss25} and \texttt{gloss50} use 25\% and 50\% of the glossed items (the 25\% subset is nested within the 50\% subset, and G1--G3 share the same underlying items).}
\label{tab:arms}
\end{table*}

\begin{table}[t]
\centering\small
\setlength{\tabcolsep}{4pt}
\begin{tabular}{@{}lrrrr@{}}
\toprule
 & \textbf{chain} & \textbf{chain} & \textbf{+G1--3} & \textbf{+G1--3} \\
 & s13 & s14 & s13 & s14 \\
\midrule
\multicolumn{5}{@{}l}{\emph{glossing a given sentence}}\\
G1 units            & 24.4\% & 25.2\% & \textbf{53.6\%} & \textbf{53.2\%} \\
\addlinespace[2pt]
\multicolumn{5}{@{}l}{\emph{following a forced gold gloss}}\\
\textsc{person}     & 36\% & 43\% & \textbf{81\%} & \textbf{88\%} \\
\quad unrelated     & 0\%  & 0\%  & 0\% & 0\% \\
\textsc{plural}     & 36\% & 25\% & \textbf{66\%} & \textbf{66\%} \\
\quad unrelated     & 0\%  & 0\%  & 0\% & 0\% \\
word $\Delta\log p$ & 2.45 & 3.13 & \textbf{6.26} & \textbf{7.93} \\
\quad unrelated     & 0.06 & 0.17 & 0.05 & 0.07 \\
gold-gloss gain     & 14.2 & 15.3 & \textbf{23.5} & \textbf{23.2} \\
repair slope        & 14.1 & 14.4 & \textbf{22.1} & \textbf{22.1} \\
\addlinespace[2pt]
\multicolumn{5}{@{}l}{\emph{the gloss it writes}}\\
gloss chrF          & 47.3 & 46.6 & 47.1 & 46.9 \\
ERG F1              & .53 & .44 & .51 & .49 \\
PERSON F1           & .73 & .74 & .74 & .71 \\
\addlinespace[2pt]
\multicolumn{5}{@{}l}{\emph{translation, chrF against control}}\\
AmericasNLP         & $-$0.85* & $+$0.21 & \textbf{$-$2.21*} & \textbf{$-$1.39*} \\
scraped             & $-$0.05 & $-$0.46 & \textbf{$-$2.25*} & \textbf{$-$2.57*} \\
\bottomrule
\end{tabular}
\caption{Chain arm with and without standalone gloss tasks (G1--G3). \emph{gold-gloss gain} is greedy chrF under a forced gold gloss minus chrF under the self-generated gloss (strict parsing, 819--821 of the 822 glossed held-out sentences); \emph{repair slope} is the per-sentence chrF gain per full repair of the self-generated gloss toward gold (Appendix~\ref{sec:ablations}). Bottom rows report greedy chrF relative to control (* = 95\% bootstrap CI excludes zero). Item counts for perturbation rows match Table~\ref{tab:sensitivity}.}
\label{tab:better}
\end{table}

\paragraph{Self-gloss perturbations.}
On the model's \emph{own} free glosses (1,054--1,092 \textsc{person} items; 105--123 \textsc{plural} items across \texttt{fst}, \texttt{leipzig-es}, and \texttt{leipzig} on the AmericasNLP and scraped test sets), \textsc{person} flip rates are 29\%/30\% (\texttt{chain} s13/s14) vs.\ 70\%/70\% (\texttt{+G1--3}), with 0--1\% for unrelated edits; target-word $\Delta\log p$ is $+1.98/+1.93$ vs.\ $+5.41/+5.89$ nats (unrelated: $0.00/+0.02$ vs.\ $+0.07/+0.06$); and corrupting own \textsc{person} glosses changes chrF by $-0.64$/$-0.53$ (\texttt{chain}) vs.\ $-1.09$/$-1.05$ (\texttt{+G1--3}). A separate ``corrected own-gloss'' condition was not run because only 1--2 sentences per model admitted a single-tag correction.

\section{Ablations}
\label{sec:ablations}

\paragraph{Natural vs.\ synthetic conventions.}
Table~\ref{tab:conv} splits scraped-set chrF differences (strict parsing, greedy) by convention. \texttt{leipzig-es} and \texttt{free-es} are trained only on naturally occurring glosses; \texttt{fst} mixes natural and generated items. The gloss-route loss of \textbf{+G1--3} holds on natural-only conventions, where \textbf{chain} shows none and direct translation stays near control, locating the degradation in the added gloss supervision rather than in the chain format or synthetic data. The loss is roughly three times larger on \texttt{fst}; because \texttt{fst} is also the only convention that supplies Bribri lemmas, this difference may reflect lexical error propagation as well as synthetic exposure.

\begin{table}[t]
\centering\small
\setlength{\tabcolsep}{3pt}
\begin{tabular}{@{}lrrrr@{}}
\toprule
 & \multicolumn{2}{c}{natural-only} & \multicolumn{2}{c}{\texttt{fst}} \\
\cmidrule(lr){2-3}\cmidrule(lr){4-5}
 & s13 & s14 & s13 & s14 \\
\midrule
\multicolumn{5}{@{}l}{+G1--3} \\
\quad gloss $-$ ctrl   & $-$1.46* & $-$1.53* & $-$3.54* & $-$4.54* \\
\quad gloss $-$ direct & $-$1.26* & $-$1.41* & $-$4.55* & $-$3.32* \\
\quad direct $-$ ctrl  & $-$0.21  & $-$0.12  & $+$1.01  & $-$1.22 \\
\addlinespace
\multicolumn{5}{@{}l}{chain} \\
\quad gloss $-$ ctrl   & $+$0.67  & $+$0.68  & $-$1.28  & $-$2.66* \\
\bottomrule
\end{tabular}
\caption{Scraped-set chrF differences by convention (greedy, strict):
natural-only conventions \texttt{leipzig-es} and \texttt{free-es}
($n{=}681$) against \texttt{fst} ($n{=}282$). \emph{gloss} and
\emph{direct} are the arm's output through its own gloss and
translating directly. * = 95\% paired bootstrap CI excludes zero.}
\label{tab:conv}
\end{table}

\paragraph{Oracle gloss repair.}
We replace a random $k\%$ of self-generated gloss units with gold units ($k\in\{0,25,50,75,100\}$) and decode greedily (822 glossed scraped sentences; Table~\ref{tab:repair}). chrF rises monotonically with $k$ in every run and convention. Per-sentence least-squares slopes are 22.1 chrF per full repair for \textbf{+G1--3} vs.\ 14.1/14.4 for \textbf{chain}, a difference of $+8.0$ [6.6, 9.4] (s13) and $+7.7$ [6.2, 9.2] (s14). At $k{=}0$ both arms write glosses of equal quality (${\approx}47$ gloss chrF), yet only \textbf{+G1--3} falls below its own direct output ($-1.90$/$-2.09$, CIs exclude zero; chain $+0.00$/$+0.06$). At $k{=}25$ +G1--3 already exceeds its direct output while remaining behind chain; the arms are level at $k{=}50$ (gloss chrF $\approx$70), and +G1--3 leads by 3.5--3.6 chrF at $k{=}75$ and 5.5--7.1 at $k{=}100$. Slopes are steepest on \texttt{fst} (+36 chrF for \textbf{+G1--3}), where glosses carry Bribri lemmas.

\begin{table}[t]
\centering\small
\setlength{\tabcolsep}{3pt}
\begin{tabular}{@{}lrrrrrr@{}}
\toprule
\textbf{run} & \textbf{0} & \textbf{25} & \textbf{50} & \textbf{75} & \textbf{100} & \textbf{direct} \\
\midrule
chain s13   & 36.38 & 38.56 & 40.90 & 46.38 & 50.53 & 36.37 \\
chain s14   & 36.36 & 39.41 & 42.43 & 47.12 & 51.61 & 36.30 \\
+G1--3 s13  & 34.13 & 38.18 & 42.23 & 50.00 & 57.64 & 36.04 \\
+G1--3 s14  & 33.85 & 38.01 & 42.44 & 50.60 & 57.07 & 35.93 \\
\midrule
gloss chrF  & ${\approx}47$ & & ${\approx}70$ & & 100 & \\
\bottomrule
\end{tabular}
\caption{Translation chrF when $k\%$ of the self-generated gloss is replaced by gold (scraped, greedy, strict).}
\label{tab:repair}
\end{table}

\paragraph{Prompted convention on AmericasNLP.}
Free decoding on AmericasNLP uses \texttt{leipzig}, seen only in synthetic data. Prompting with the natural conventions \texttt{leipzig-es} or \texttt{free-es} changes chrF by $-0.58$ to $-0.02$ and does not remove the loss: \textbf{+G1--3} remains 1.40--2.52 chrF below control and 1.56--2.37 below its own direct output (all CIs exclude zero).

\paragraph{Pass-matched control.} Training the control for 4,894 steps
(2.64 passes, matching +G1--3) rather than 9,507 leaves it unchanged, and
+G1--3's direct output is indistinguishable from it, while its gloss route
remains significantly below it on both seeds. Table~\ref{tab:passmatched} reports these data.

\begin{table}[t]\centering\footnotesize
\setlength{\tabcolsep}{4pt}
\begin{tabular}{lrr}
\toprule
 & AmNLP & scraped \\
\midrule
ctrl$_{2.64}$ $-$ ctrl       & $-$0.24  & $-$0.56 \\
direct s13 $-$ ctrl$_{2.64}$ & $-$0.63  & $+$0.68 \\
direct s14 $-$ ctrl$_{2.64}$ & $+$0.09  & $+$0.19 \\
gloss s13 $-$ ctrl$_{2.64}$  & $-$1.98* & $-$1.70* \\
gloss s14 $-$ ctrl$_{2.64}$  & $-$1.95* & $-$1.88* \\
\bottomrule
\end{tabular}
\caption{Pass-matched control (ctrl$_{2.64}$: 4,894 steps, 2.64 passes,
seed 13), greedy chrF. \emph{direct} and \emph{gloss} rows are +G1--3
translating directly and through its own gloss; the s14 rows compare
across seeds. Beam-4 differences for the first three rows span $-$0.62
to $+$0.44, all CIs including zero. * = 95\% paired bootstrap CI
excludes zero.}
\label{tab:passmatched}
\end{table}

\paragraph{Natural glosses only.} Both arms retrained on the 4,082
published items (seed 13), with no synthetic glosses. Table~\ref{tab:natonly} reports these data.

\begin{table}[t]\centering\footnotesize
\setlength{\tabcolsep}{4pt}
\begin{tabular}{lrr}
\toprule
 & chain & +G1--3 \\
\midrule
G1 units                    & 26.1\%   & 53.5\% \\
gloss chrF                  & 47.94    & 47.62 \\
\textsc{person} flips, gold & 13\%     & 67\% \\
\textsc{person} flips, own  & 11\%     & 54\% \\
repair slope                & 11.6     & 19.1 \\
\addlinespace
\multicolumn{3}{l}{\emph{gloss route $-$ own direct}} \\
\quad AmericasNLP           & $-$0.67* & $-$2.14* \\
\quad scraped               & $-$0.61  & $-$1.48* \\
\bottomrule
\end{tabular}
\caption{Both arms retrained on the 4,082 published glossed items only
(seed 13, greedy, strict). Repair-slope difference $+$7.5 [5.9, 9.2]
chrF per full repair ($n{=}820$). On the natural-convention subset
($n{=}681$) neither arm differs significantly from control ($+$0.82,
$+$0.57). * = 95\% paired bootstrap CI excludes zero.}
\label{tab:natonly}
\end{table}
\section{Prompt Templates}
\label{sec:prompts}

All tasks are chats with a system turn and a user turn; the supervised target is the assistant turn. \texttt{\{style\}} names one of the five conventions in every gloss prompt. Every gloss task shares the system preamble \emph{``You are an expert linguist of Bribri (bzd), a Chibchan language of Costa Rica''}, and every translation task uses \emph{``You are an expert translator from Spanish into Bribri (bzd), a Chibchan language of Costa Rica, in the Jara (2018) orthography''}.

\paragraph{G1, \texttt{g1\_gloss}.}
\begin{quote}\footnotesize\ttfamily
sys: \dots Gloss the Bribri sentence word by word in the requested style:
exactly one gloss per Bribri word, in order, separated by spaces, enclosed in
<gloss></gloss> tags, with no explanation.\\
usr: Glosa palabra por palabra (estilo: \{style\}): <bzd>\{bribri\}</bzd>\\
ast: <gloss>\{gloss\}</gloss>
\end{quote}

\paragraph{G2, \texttt{g2\_realize}.}
\begin{quote}\footnotesize\ttfamily
sys: \dots Write the Bribri sentence that the word-by-word gloss describes, in
the Jara (2018) orthography, enclosed in <bzd></bzd> tags, with no
explanation.\\
usr: Oraci\'on bribri de esta glosa (estilo: \{style\}): <gloss>\{gloss\}</gloss>\\
ast: <bzd>\{bribri\}</bzd>
\end{quote}

\paragraph{G3, \texttt{g3\_word}.}
\begin{quote}\footnotesize\ttfamily
sys: \dots Give the gloss of the requested word of the Bribri sentence in the
requested style, enclosed in <gloss></gloss> tags, with no explanation.\\
usr: Glosa la palabra \{pos\} (<<\{word\}>>) (estilo: \{style\}): <bzd>\{bribri\}</bzd>\\
ast: <gloss>\{unit\}</gloss>
\end{quote}

\paragraph{Chain, \texttt{es2gloss\_bzd}.}
\begin{quote}\footnotesize\ttfamily
sys: \dots First write the interlinear gloss of your Bribri translation in the
requested style inside <gloss></gloss>, then the Bribri translation inside
<bzd></bzd>.\\
usr: Traduce al bribri con glosa (estilo: \{style\}): <spa>\{spanish\}</spa>\\
ast: <gloss>\{gloss\}</gloss> <bzd>\{bribri\}</bzd>
\end{quote}

\paragraph{Translation, \texttt{es2bzd}} (the evaluated task in every arm; the \emph{no gloss} condition is the control under this prompt).
\begin{quote}\footnotesize\ttfamily
sys: \dots Write Bribri in the Jara (2018) orthography: nasal vowels with a
tilde, tones with grave and acute accents, \"e \"o for the lax vowels, and '
for the glottal stop. Answer with the Bribri translation only, enclosed in
<bzd></bzd> tags, with no explanation.\\
usr: Traduce al bribri: <spa>\{spanish\}</spa>\\
ast: <bzd>\{bribri\}</bzd>
\end{quote}
The mixtures also contain \texttt{bzd2es} (\texttt{Traduce al espa\~nol:}) and tagged back-translation, which prefixes a \texttt{<bt>} line to the \texttt{es2bzd} request.

In the \emph{gold} and \emph{corrupt} conditions, the assistant turn is pre-filled with the gloss and the opening Bribri tag, and the model continues. In free decoding, glossed scraped sentences are prompted with their own gold style; AmericasNLP and unglossed scraped sentences use \texttt{estilo: leipzig}, a convention the model has seen only in synthetic data.

\section{Metric Definitions}
\label{sec:metrics}

\textbf{Exact gloss unit.} The gold gloss is split into one unit per Bribri word (a bracketed feature list containing spaces counts as one unit); accuracy is the share of positions whose predicted unit matches the gold string exactly. Only sentences with one gold unit per word are evaluated (822).

\textbf{Category F1, G1.} Units are mapped to categories with a reviewed tag map, word-aligned, with \textsc{person} required to match the digit. Only styles that mark a category are scored for it.

\textbf{Category F1, chain.} The chain model glosses its own translation, so units do not align with the reference. Per sentence and category we compare multisets of category values: TP is the intersection size, summed over the 822 sentences.

\textbf{Sensitivity.} With the assistant turn pre-filled with the gloss and the opening Bribri tag, we teacher-force the gold Bribri and take the summed token log-probability, once after the gold gloss and once after the corrupted gloss; $\Delta\log p$ is the former minus the latter, reported over the whole Bribri span and over the tokens of the corrupted word alone. The \emph{unrelated} rows repeat this with an edit to a different word of the same gloss.

\textbf{Flip rate.} Decoding greedily from the gold-gloss prefix and from the corrupted prefix, a \textsc{person} $a\!\to\!b$ item flips when the corrupted decode contains more person-$b$ and fewer person-$a$ pronouns than the gold-gloss decode; a \textsc{plural} item flips when it contains fewer \emph{-pa} forms. Only items whose gold word overtly carries the category are scored. The baseline applies the same test to the unrelated-corruption decode.

\textbf{Confidence intervals.} All brackets are 95\% percentile bootstrap intervals over items, 2{,}000 draws; chrF comparisons use a paired bootstrap over sentences, 1{,}000 draws.

\textbf{Format compliance.} A free output counts as compliant when it contains a non-empty \texttt{<gloss>} and a complete \texttt{<bzd>}. The chain arm reaches 99.85\% and the combined arm 99.9\%, with 0.1\% of the latter reaching the decode limit.

\textbf{Compute.} 2$\times$A40 (48\,GB) per run, bf16, DDP. Twelve runs, 101.4 hours wall clock, 203 A40 GPU-hours of training, plus about 4.2 hours of evaluation.

\end{document}